\documentclass[11pt,a4paper]{article}

\usepackage[margin=1in]{geometry}
\usepackage{graphicx,amsmath,amssymb,xcolor,titlesec}
\usepackage[superscript,noadjust]{cite}
\usepackage[unicode=true,breaklinks=true]{hyperref}
\hypersetup{colorlinks=true,linkcolor=blue,citecolor=black,urlcolor=blue,
  bookmarksopen=true,bookmarksnumbered=true}
\titleformat{\section}{\large\bfseries}{}{0em}{}
\titleformat{\subsection}{\normalsize\bfseries}{}{0em}{}
\titleformat{\subsubsection}{\normalsize\bfseries\itshape}{}{0em}{}
\makeatletter
\renewenvironment{thebibliography}[1]
  {\list{\arabic{enumiv}.}{\usecounter{enumiv}\settowidth\labelwidth{#1.}%
      \leftmargin\labelwidth\advance\leftmargin\labelsep
      \setlength\itemsep{0.35em}\setlength\parsep{0pt}}\sloppy}
  {\endlist}
\makeatother

\newcommand{\papertitle}{PhysCAD: physics-grounded text-to-CAD benchmarking and preference optimization}
\newcommand{\paperabstract}{Large language models have enabled Text-to-CAD systems that generate editable parametric models from natural-language descriptions. However, these systems are evaluated mainly in terms of program executability, geometric similarity, or visual plausibility. It therefore remains unclear whether a generated model can enter a simulation workflow and remain structurally reliable under load. We present PhysCAD, a framework in which a single pipeline, comprising program execution, volumetric meshing, and static finite-element analysis, serves as both the evaluation criterion and the source of the training signal. As the evaluation criterion, the pipeline underlies PhysCAD-Bench, a benchmark that pairs a simulation-screened corpus of text descriptions, CadQuery programs, and reference models with a unified evaluation protocol. The protocol measures pipeline reachability, geometry consistency, and Strict Static Pass, a static reliability criterion that combines solver completion, safety factors, and a displacement limit. As the source of the training signal, the same pipeline is run offline, and the outcomes are converted into preference pairs. Supervised fine-tuning first establishes an executable CadQuery prior, and Direct Preference Optimization then enables a discrete program generator to learn from non-differentiable finite-element feedback without any simulator calls during gradient updates. On 1,200 test prompts, the resulting model, PhysCAD-DPO, achieves a Strict Static Pass rate of 78.5\%, compared with 60.0\% after supervised fine-tuning. The proportion of outputs satisfying both the static and geometric criteria increases from 35.0\% to 50.8\%. PhysCAD provides a reproducible basis for evaluating and improving simulation-compatible Text-to-CAD generation under a controlled static-analysis protocol.}
\newcommand{\keywords}{Computer-aided design; text-to-CAD generation; finite element analysis; preference optimization; structural reliability}
\newcommand{\subjectarea}{Artificial Intelligence}

\begin{document}
{\Large\bfseries\papertitle\par}
% Uncomment the next line for an anonymous copy.
% \def\blindcopy{1}
\ifdefined\blindcopy\else
{\small Zhijing~Yang\raisebox{.45ex}{\fontsize{8}{9}\selectfont 1}, Jiahan~Chen\raisebox{.45ex}{\fontsize{8}{9}\selectfont 1}, Jiasheng~Xue\raisebox{.45ex}{\fontsize{8}{9}\selectfont 1}, Feng~Yuan\raisebox{.45ex}{\fontsize{8}{9}\selectfont 2}, Yin~Li\raisebox{.45ex}{\fontsize{8}{9}\selectfont 2}, Tianshui~Chen\raisebox{.45ex}{\fontsize{8}{9}\selectfont 1}\par}
{\small \raisebox{.45ex}{\fontsize{8}{9}\selectfont 1} Guangdong University of Technology, Guangzhou, China\\\raisebox{.45ex}{\fontsize{8}{9}\selectfont 2} Institute of Software Application Technology, Guangzhou 511458, China\par}
\fi
\textbf{ABSTRACT}\\
\paperabstract

\textbf{KEYWORDS}\\
\keywords

\textbf{SUBJECT AREA:} \subjectarea

% === Introduction ===
\section*{INTRODUCTION}

Engineering products are increasingly conceived, evaluated, and refined in digital environments before they are manufactured. Parametric computer-aided design (CAD) models are central to this workflow because they encode editable geometry and construction logic that can be transferred to downstream simulation, optimization, and manufacturing.\cite{r01,r02,r03} As generative models and large language models (LLMs) are increasingly applied to engineering design, manufacturing, and mechanics,\cite{r04,r05,r06,r07} Text-to-CAD has emerged as a natural-language interface for parametric design. Building on sequence models of sketch-and-extrude histories,\cite{r08,r09} recent systems generate CAD construction sequences or executable programs from text, images, or point clouds.\cite{r10,r11,r12,r13,r14,r15,r16,r17,r18,r19,r20,r21,r22,r23,r24} Some methods first plan the sequence of CAD operations,\cite{guo2026plan} whereas others encode geometric constraints in a hierarchical graph.\cite{gong2026graph} Further work incorporates reinforcement learning, larger program corpora, and requirement-driven design.\cite{r25,r26,r27,r28,r29} The practical value of these systems ultimately depends on whether the generated models can support downstream engineering validation.

Current evaluation practice does not address this question. Text-to-CAD methods are assessed mainly in terms of program executability, parameter accuracy, geometric similarity measures such as the Chamfer distance,\cite{r30,r31} or the quality of rendered views.\cite{r32} These criteria are necessary, but they do not establish engineering usability. In other generative tasks, facial expression edits must preserve speech-related mouth movements,\cite{chen2026learning} and furniture layouts must respect room geometry.\cite{yang2026agentic} A generated program may execute and produce a plausible solid, yet fail during volumetric meshing or finite-element solving because of degenerate dimensions, disconnected topology, or unstable geometric configurations. Even when the simulation completes, the resulting structure may exhibit insufficient safety margins or excessive deformation under a controlled load case. Recent benchmarks have extended evaluation to executable requirement tests, industrial program reasoning, multimodal reconstruction, graded geometric complexity, and assembly structure,\cite{r33,r34,r35,r36,r37} and compiler-based verification has been proposed for grading generated programs.\cite{r38} Nevertheless, finite-element reachability and static structural reliability remain outside the primary scope of most of these protocols, and the reference models in existing corpora are not necessarily screened for compatibility with simulation workflows.

Closing this gap is difficult because physics-aware design and language-driven CAD generation have developed largely independently. Simulation-driven methods such as topology and shape optimization directly optimize stiffness, stress, displacement, or material use, but they operate on continuous density fields, meshes, or explicitly parameterized geometries.\cite{r39,r40,r41,r42,r43} In contrast, Text-to-CAD systems generate discrete programs composed of API calls, geometric operations, and numerical parameters. Gradient-based physical optimization cannot be applied directly to such programs, and online finite-element feedback is costly because every candidate must be executed, meshed, and solved. Feedback-driven training of CAD generators has used visual preference,\cite{r13} geometric reward,\cite{r12} or programmatic feedback,\cite{r27} whereas other work has used simulation feedback to assess the physical stability of generated 3D assets.\cite{r44,r45,r46} Preference learning provides an alternative when supervision is available as comparative outcomes rather than as differentiable rewards.\cite{r47,r48,r49}

In this work, we present PhysCAD, a framework built on a single idea: a pipeline that carries a CAD program through solid construction, volumetric meshing, and static finite-element analysis can serve as both the criterion for evaluating Text-to-CAD generation and the source of the signal for training it. As the evaluation criterion, the pipeline underlies PhysCAD-Bench, which addresses the question of how static reliability can be measured. PhysCAD-Bench combines a simulation-screened corpus of design descriptions, CadQuery programs,\cite{r50} and reference CAD models with a unified protocol that analyzes each generated program under controlled, geometry-adaptive load cases. Each program is scored on stage-wise pipeline reachability, reference-based geometry consistency, and Strict Static Pass (SSP), a criterion that combines solver completion, safety factors, and a displacement limit. As the source of the training signal, the same pipeline addresses the question of how a discrete program generator can learn from finite-element outcomes that are non-differentiable and too costly to obtain online. Supervised fine-tuning (SFT) first establishes an executable CadQuery prior. Candidate programs sampled from the resulting model are then evaluated offline, and the outcomes are converted into preference pairs for Direct Preference Optimization (DPO),\cite{r49} so that no simulator is called during gradient updates.

Experiments on 1,200 test prompts show that completing the simulation does not ensure static reliability: the two specialized Text-to-CAD generators complete the simulation for 93.3\% of the prompts but satisfy SSP for only 58.8\% and 63.2\%, respectively. The experiments also show that offline simulation outcomes provide an effective training signal. The resulting model, PhysCAD-DPO, reaches an SSP rate of 78.5\%, compared with 60.0\% for the supervised model, while maintaining a pipeline reachability of 95.8\%. The proportion of outputs that satisfy both the static and geometric criteria increases from 35.0\% to 50.8\%. An ablation study further shows that preferences based on geometry alone improve the SSP rate, but the gain is smaller than that obtained with simulation-derived preferences. Taken together, these results show that static simulation outcomes can serve as a criterion that is both measurable and learnable for Text-to-CAD generation under a controlled static-analysis protocol.

% === Materials and methods ===
\section*{MATERIALS AND METHODS}

\subsection*{Framework overview}

PhysCAD is organized around a single execution-to-simulation pipeline. Given a CAD program, the pipeline constructs the solid, generates a volumetric mesh, and performs a static finite-element analysis. The pipeline returns an outcome record that specifies the stage reached, the geometric distance to the reference model, and the static criteria that are satisfied. The framework uses this record in two ways (Figures~1 and 2). When the pipeline is applied to the output of a model for a test prompt, the record is the evaluation result. The corpus, protocol, and metrics that make this evaluation controlled and comparable constitute PhysCAD-Bench. When the pipeline is applied offline to candidate programs that are sampled for training prompts, the records are converted into preference pairs. These pairs supervise the second stage of a two-stage training procedure, which requires no access to the simulator during gradient updates. The evaluation criterion and the training signal therefore share a single definition of static reliability. The following sections describe PhysCAD-Bench, the two-stage training procedure, and the settings of the baseline comparison, the ablation study, and the statistical analysis.

\subsection*{PhysCAD-Bench}

In PhysCAD-Bench, the pipeline serves as the evaluation criterion (Figure~1). Executability and geometric similarity do not indicate whether a generated program can enter a simulation workflow or, if it cannot, at which stage it fails. PhysCAD-Bench addresses this limitation with four components: a simulation-screened corpus of design descriptions, CadQuery programs, and reference CAD models; an execution-to-simulation pipeline that records modeling, meshing, and solving as separate stages; a static-analysis protocol that fixes the material and assigns the load cases; and metrics that cover pipeline reachability, geometry consistency, and static reliability. Together, these components provide a controlled protocol under which generators can be compared and failures can be located. The benchmark is intended as a comparison protocol and does not certify engineering validity.

\begin{figure}[!htbp]
\centering
\includegraphics[width=\linewidth]{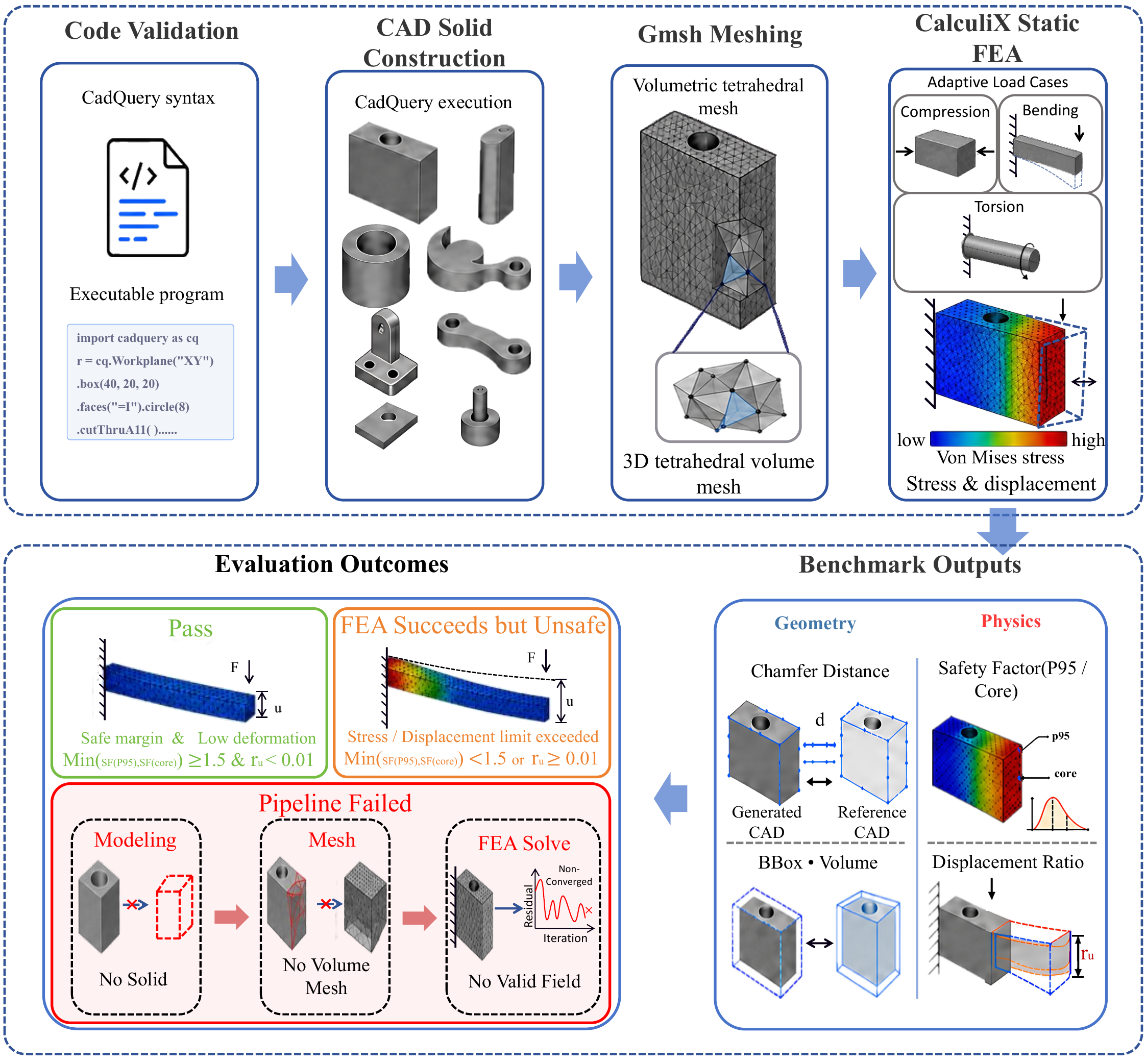}
\par\smallskip\raggedright\small\textbf{Figure 1.} PhysCAD-Bench evaluation pipeline. A generated CAD program is executed, meshed, and evaluated under static loading. Strict Static Pass (SSP) is determined from the model's primary load case.
\end{figure}

\subsubsection*{Benchmark corpus}

The corpus was constructed from intermediate-level Text2CAD descriptions and the corresponding CadQuery programs released with CAD-Coder.\cite{r10,r12} Intermediate-level prompts were chosen because beginner-level prompts are often underspecified, which makes physical failures difficult to attribute, whereas expert-level prompts resemble step-by-step modeling instructions. We required a unique intermediate-level description for each retained model identifier. Each sample contains a design description, a reference CadQuery program, and the reference CAD model that is obtained by executing this program.

The reference models were screened in two steps. In the first step, 146,635 of the 156,954 source models had a recorded solution for the primary load case. In the second step, each of these models was rendered as a six-view contact sheet for classification into one of three classes by a vision-language model (Qwen3.5-27B). Simple shapes are basic connected solids such as cuboids, cylinders, and simple extrusions. Complex shapes are connected parts with features such as holes, slots, steps, brackets, frames, or non-uniform cross-sections.

The third class comprises disconnected multibody structures, which were excluded because separated or floating solids make reference matching, meshing, and the assignment of boundary conditions ambiguous. Of the 146,635 models, 12,813 belonged to this class and 9,746 had no usable classification. The classifier was used only for this coarse filtering and for balancing the two retained classes. The shape labels were spot-checked manually.

Of the remaining 124,076 models, 122,271 could be matched to a unique description. One program could not be parsed. Records with identical CadQuery source code, abstract syntax trees, or normalized descriptions were grouped before the corpus was split. Of the 107,709 groups so obtained, 485 were reserved or awaiting review and 217 had conflicting labels, leaving 107,007 groups for sampling. No model identifier, CadQuery source code, abstract syntax tree, or normalized description occurred in more than one split.

The final corpus contains 20,000 training prompts (7,000 simple and 13,000 complex), 1,000 validation prompts (350 simple and 650 complex), and 1,200 test prompts (420 simple and 780 complex) (Table~S1A). The proportions of simple and complex shapes are therefore the same in the three splits. The training and validation splits also have the same distribution of primary load cases, whereas bending and torsion each account for 25\% of the test prompts (Table~S1B). The test split comprises an initial sample of 1,000 prompts and a further 200 sampled by shape complexity, primary load case, and reference SSP. Most test descriptions were compared manually with the corresponding renderings, including all 200 additional prompts before inference.

The training split was used for Stage~1 SFT and for candidate generation, and the preference pairs derived from training prompts were used for the gradient updates of Stage~2. The validation split was used to compute the Stage~1 validation loss and for candidate generation, and the preference pairs derived from validation prompts were used only to monitor the DPO loss. The Stage~2 checkpoint was selected by the joint pass rate on the validation split. Test prompts were excluded from gradient updates and checkpoint selection. We used them for evaluation.

\noindent\begin{minipage}{\linewidth}
\raggedright\textbf{Table S1A.} Corpus splits and reference-model checks\par\medskip
\centering
\begingroup\setlength{\tabcolsep}{2.8pt}\renewcommand{\arraystretch}{1.25}
\fontsize{10}{12}\selectfont
\begin{tabular*}{\linewidth}{@{\extracolsep{\fill}}lrrrrrr@{}}\hline
\noalign{\vskip 4pt}\shortstack[l]{Split} & \shortstack[r]{Prompts} & \shortstack[r]{Simple} & \shortstack[r]{Complex} & \shortstack[r]{CAD\\built} & \shortstack[r]{Primary case\\solved} & \shortstack[r]{Reference\\SSP}\\[3pt]\hline\noalign{\vskip 2pt}
Train & 20,000 & 7,000 & 13,000 & 20,000 & 20,000 & ---\\
Validation & 1,000 & 350 & 650 & 1,000 & 1,000 & ---\\
Test & 1,200 & 420 & 780 & 1,200 & 1,200 & 1,000 (83.3\%)\\
\hline\end{tabular*}\endgroup
\par\medskip\raggedright\footnotesize Counts of successful CAD builds and primary solves refer to initial screening. Of the 1,200 test references, 1,000 met SSP and 200 did not. Dashes indicate that SSP rates are not reported for the training and validation splits.
\end{minipage}\par

\noindent\begin{minipage}{\linewidth}
\raggedright\textbf{Table S1B.} Primary load cases of the reference models by split\par\medskip
\centering
\begingroup\setlength{\tabcolsep}{2.8pt}\renewcommand{\arraystretch}{1.25}
\fontsize{10}{12}\selectfont
\begin{tabular*}{\linewidth}{@{\extracolsep{\fill}}lrrr@{}}\hline
\noalign{\vskip 4pt}\shortstack[l]{Primary load case} & \shortstack[r]{Training} & \shortstack[r]{Validation} & \shortstack[r]{Test}\\[3pt]\hline\noalign{\vskip 2pt}
X-axis compression & 1,800 (9.0\%) & 90 (9.0\%) & 180 (15.0\%)\\
Y-axis compression & 1,600 (8.0\%) & 80 (8.0\%) & 180 (15.0\%)\\
Z-axis compression & 6,400 (32.0\%) & 320 (32.0\%) & 240 (20.0\%)\\
Long-axis cantilever bending & 6,600 (33.0\%) & 330 (33.0\%) & 300 (25.0\%)\\
Long-axis torsion & 3,600 (18.0\%) & 180 (18.0\%) & 300 (25.0\%)\\
Total & 20,000 & 1,000 & 1,200\\
\hline\end{tabular*}\endgroup
\par\medskip\raggedright\footnotesize Counts are reference models; percentages are within each split. Each model contributes one primary case. Auxiliary cases are excluded.
\end{minipage}\par

\subsubsection*{Execution-to-simulation pipeline}

Each generated program was executed with CadQuery in an isolated environment.\cite{r50} An output was recorded as a modeling failure if execution failed, no valid solid was returned, the dimensions were severely degenerate, or STEP export failed. For valid solids, the volume, mass, bounding-box dimensions, aspect ratio, and solid count were recorded. Each STEP solid was converted into a tetrahedral volume mesh with Gmsh.\cite{r51} We used first-order tetrahedral elements (C3D4). For a part with longest bounding-box side L, the initial target element sizes ranged from L/20 to L/8. If meshing failed, we retried with ranges of L/28--L/10, L/35--L/12, and L/45--L/15. An output was recorded as a meshing failure if no valid finite-element input mesh was produced. Meshed models were subjected to static analysis with a linear-elastic material model and geometric nonlinearity enabled in CalculiX.\cite{r52} An output was recorded as a solving failure if the primary load case did not complete.

The main evaluation was performed with CadQuery 2.7.0, Gmsh 4.13.1, and CalculiX 2.10. The time limits were 20 s per CAD program, 50 s per meshing attempt, and 80 s per solver call. Because modeling, meshing, and solving are recorded as separate stages, each outcome identifies the stage at which a program fails. An output that completes all three stages is said to achieve pipeline success.

\subsubsection*{Static-analysis protocol}

All models were assigned the same linear-elastic, aluminum-like material,

\begin{equation}\label{eq:1}
E=70{,}000\,\mathrm{MPa},\quad \nu=0.33,\quad \sigma_y=250\,\mathrm{MPa},\quad
\rho=2.7\times10^{-3}\,\mathrm{g/mm}^{3},
\end{equation}

where $E$ is the elastic modulus, $\nu$ is the Poisson ratio, $\sigma_y$ is the yield strength, and $\rho$ is the density. This setting is not intended to represent a particular product; it provides a common basis for comparison. One CAD length unit corresponded to 1 mm. We used a consistent mm--tonne--s system, with force in N and stress in MPa. The yield strength enters the safety factors, not the linear-elastic material law. Gravity calculations used a density of $2.7\times10^{-9}$ tonne/mm$^{3}$.

Load cases were assigned according to the bounding-box dimensions and the solid count of the evaluated model. The ratios among the longest, intermediate, and shortest bounding-box dimensions were used to classify each model according to the first applicable rule in Table~S4. For each model, one load case was designated as the primary case: Z-axis compression for compact models, long-axis compression for mildly anisotropic models, long-axis bending for beam- or column-like and plate- or sheet-like models, and torsion for shaft-like models. SSP is determined by the primary case only, and the remaining cases were retained for diagnosis.

\noindent\begin{minipage}{\linewidth}
\raggedright\textbf{Table S4.} Assignment of static load cases\par\medskip
\centering
\begingroup\setlength{\tabcolsep}{2.8pt}\renewcommand{\arraystretch}{1.25}
\fontsize{10}{12}\selectfont
\begin{tabular*}{\linewidth}{@{\extracolsep{\fill}}p{.18\linewidth}p{.23\linewidth}p{.20\linewidth}p{.31\linewidth}@{}}\hline
\noalign{\vskip 4pt}\shortstack[l]{Shape class} & \shortstack[r]{Selection rule} & \shortstack[r]{Primary case} & \shortstack[r]{Additional cases}\\[3pt]\hline\noalign{\vskip 2pt}
\raggedright Shaft-like & \raggedright a/b $\geq$ 3 and 0.75 $\leq$ b/c $\leq$ 1.35 & \raggedright Long-axis torsion & \raggedright Long-axis compression and bending; gravity\tabularnewline
\raggedright Plate or sheet & \raggedright b/c $\geq$ 3 & \raggedright Long-axis bending & \raggedright Thin-axis compression; gravity; long-axis compression if a/b $\geq$ 1.6\tabularnewline
\raggedright Beam or column & \raggedright a/c $\geq$ 2.8 or a/b $\geq$ 3 & \raggedright Long-axis bending & \raggedright Long-axis compression; gravity\tabularnewline
\raggedright Mildly anisotropic & \raggedright a/c $\geq$ 2.2 & \raggedright Long-axis compression & \raggedright Thin-axis compression; gravity\tabularnewline
\raggedright Compact & \raggedright No preceding match & \raggedright Z compression & \raggedright Separate X and Y compression cases; gravity\tabularnewline
\hline\end{tabular*}\endgroup
\par\medskip\raggedright\footnotesize Let a $\geq$ b $\geq$ c be the bounding-box side lengths. Use the first matching row for each evaluated geometry, not the reference geometry for all methods. Only the primary case determines SSP. Compact multibody outputs use the compact rule; disconnected mesh components are supported separately, with no intercomponent contact model.
\end{minipage}\par

For compression, the end with the smallest coordinate along the loading axis was fixed and the opposite end was compressed. For bending, the corresponding end of the longest axis was fixed, and the opposite end was loaded in the negative direction of the shorter transverse axis. The total force was obtained by multiplying the area of the projected bounding rectangle of the loaded nodes by 50 MPa for compression and 7.5 MPa for bending. This force was distributed equally among the loaded nodes. For torsion, the minimum-coordinate end of the long axis was fixed, and tangential forces were applied at the opposite end in proportion to the nodal distances from the torsion axis. The resulting torque was $(50~\mathrm{MPa})J/R$, where $J$ is the projected rectangular area times the mean squared nodal radius and $R$ is the maximum nodal radius. Radii were measured from the projected centroid of the loaded nodes.

The end regions were defined by bands of 5\%, 10\%, 15\%, and 20\% of the axial length. For single-component Z compression, the first width that included nodes at both ends was used. Otherwise, at each end, the band with the largest projected bounding rectangle was selected among those with at least four nodes and positive transverse spans. Ties were resolved in favor of the lower mean Z coordinate. Under gravity (9,810 mm/s$^2$ along $-Z$), the face with the largest projected area was supported, with the lower face preferred in a tie and the lower Z face used as a fallback. Support nodes were fixed in all three translational directions. Disconnected mesh components were constrained independently, without contact.

Because the classification depends on the geometry of the evaluated model, a generated model and the corresponding reference model may be assigned different primary cases. Even for the same case type, differences in the end regions and cross-sections can change the supported nodes, forces, and moments. The load coefficients define nominal test conditions rather than allowable stresses for a specific application.

\subsubsection*{Evaluation metrics}

\textbf{Pipeline reachability.} Over the $N$ test prompts, Model SR is the fraction of outputs that are accepted as valid solids, and Pipeline SR is the fraction of outputs that achieve pipeline success.

\textbf{Geometry consistency.} Points were sampled from the surfaces of the generated model and the reference model, and each point cloud was centered on its own bounding-box midpoint and divided by the length of its longest bounding-box side. We tessellated each surface at a tolerance of 0.001 and sampled 2,048 points uniformly over triangle areas, using vertices if no usable triangles were available. We used the bidirectional squared Chamfer distance (CD).\cite{r30,r31} It is defined as

\begin{equation}\label{eq:2}
\mathrm{CD}(P,Q)=
  \frac{1}{|P|}\sum_{p\in P}\min_{q\in Q}\lVert p-q\rVert_2^2+
  \frac{1}{|Q|}\sum_{q\in Q}\min_{p\in P}\lVert q-p\rVert_2^2,
\end{equation}

where $P$ and $Q$ denote the point sets of the generated model and the reference model, respectively. All values are reported as $\mathrm{CD}\times10^3$. CD success is the fraction of prompts for which surface sampling and CD computation succeeded; it does not serve as a pass criterion. Because CD success is evaluated on any recoverable geometry, it can exceed Model SR when surface sampling succeeds for an output that is rejected at the modeling stage. The mean and median CD are computed over the outputs for which a CD value is available.

\textbf{Static reliability.} For an output with a solved primary case, let $\sigma_{p95}$ denote the 95th percentile of the element-level von Mises stress, and let $\sigma_{\mathrm{core}}$ denote the maximum von Mises stress in the core region. The two safety factors and the normalized displacement ratio are defined as

\begin{equation}\label{eq:3}
\mathrm{SF}_{p95}=\frac{\sigma_y}{\sigma_{p95}},\qquad
\mathrm{SF}_{\mathrm{core}}=\frac{\sigma_y}{\sigma_{\mathrm{core}}},\qquad
r_u=\frac{u_{\max}}{L_{\mathrm{char}}},
\end{equation}

where $u_{\max}$ is the maximum displacement magnitude among nodes reported for the primary load case and $L_{\mathrm{char}}$ is the longest bounding-box side. For the core stress, we excluded the outer 10\% at each end of the load-case axis and took the maximum stress among elements whose nodal centroids lay in the central 80\%. If no positive core maximum was available, we used the 95th-percentile stress. The percentile-based stress reduces the sensitivity of the criterion to mesh artifacts and to stress singularities near the boundary conditions, whereas the core safety factor characterizes the main load-bearing region. SSP is defined as

\begin{equation}\label{eq:4}
\begin{aligned}
\mathrm{SSP}=\mathbf{1}\big[\, &\text{primary case solved}\land\text{recorded displacement ratio}\\
 &{}\land\mathrm{SF}_{p95}\geq1.5\land\mathrm{SF}_{\mathrm{core}}\geq1.5\land r_u<0.01\,\big].
\end{aligned}
\end{equation}

SSP-All is the fraction of all $N$ prompts with $\mathrm{SSP}=1$, and SSP-Solved is the corresponding fraction among the solved outputs, so that SSP-All equals the product of SSP-Solved and Pipeline SR. The safety factors of at least 1.5 provide a margin below yield, whereas the displacement ratio below 0.01 limits deformation relative to part size. These thresholds are benchmark conventions, not criteria for service certification.

\textbf{Joint criterion and outcome categories.} Because a safety margin can be increased by thickening sections, shortening spans, or removing features, static outcomes are interpreted jointly with geometry.

Joint Pass at CD50 (JP$_{50}$) requires that an output satisfy SSP and attain $\mathrm{CD}\times 10^3\leq 50$. It is reported over all test prompts, and an output for which CD is unavailable is not counted as a joint pass. Because the two point clouds are normalized independently, the threshold measures overall shape agreement and is not a tolerance on the dimensions or material use of a manufactured part.

For the outcome decomposition (Figure~3A; Table~S3), each output is assigned to one of six mutually exclusive categories: modeling failure, meshing failure, solving failure, solved without satisfying SSP, SSP satisfied without meeting the geometric criterion, and joint pass.

\subsection*{Two-stage training}

In two-stage training, the pipeline serves as the source of the training signal (Figure~2). The outcome of a finite-element analysis is not differentiable with respect to the generated program, and calling the simulator during optimization is costly. In addition, SFT alone teaches a model to reproduce reference programs but provides no information on whether the programs generated by the model satisfy the static criteria. The procedure therefore separates simulation from optimization. In Stage~1, the base model is fine-tuned on pairs of prompts and reference programs so that it generates executable CadQuery programs. Candidate programs sampled from the Stage~1 model are then evaluated offline with PhysCAD-Bench, and the resulting outcome records are converted into preference pairs. In Stage~2, the model is optimized on these pairs with DPO. Consequently, no simulator is called during gradient updates, and the preference signal is defined by the same criterion that is applied at test time.

\begin{figure}[!htbp]
\centering
\includegraphics[width=\linewidth]{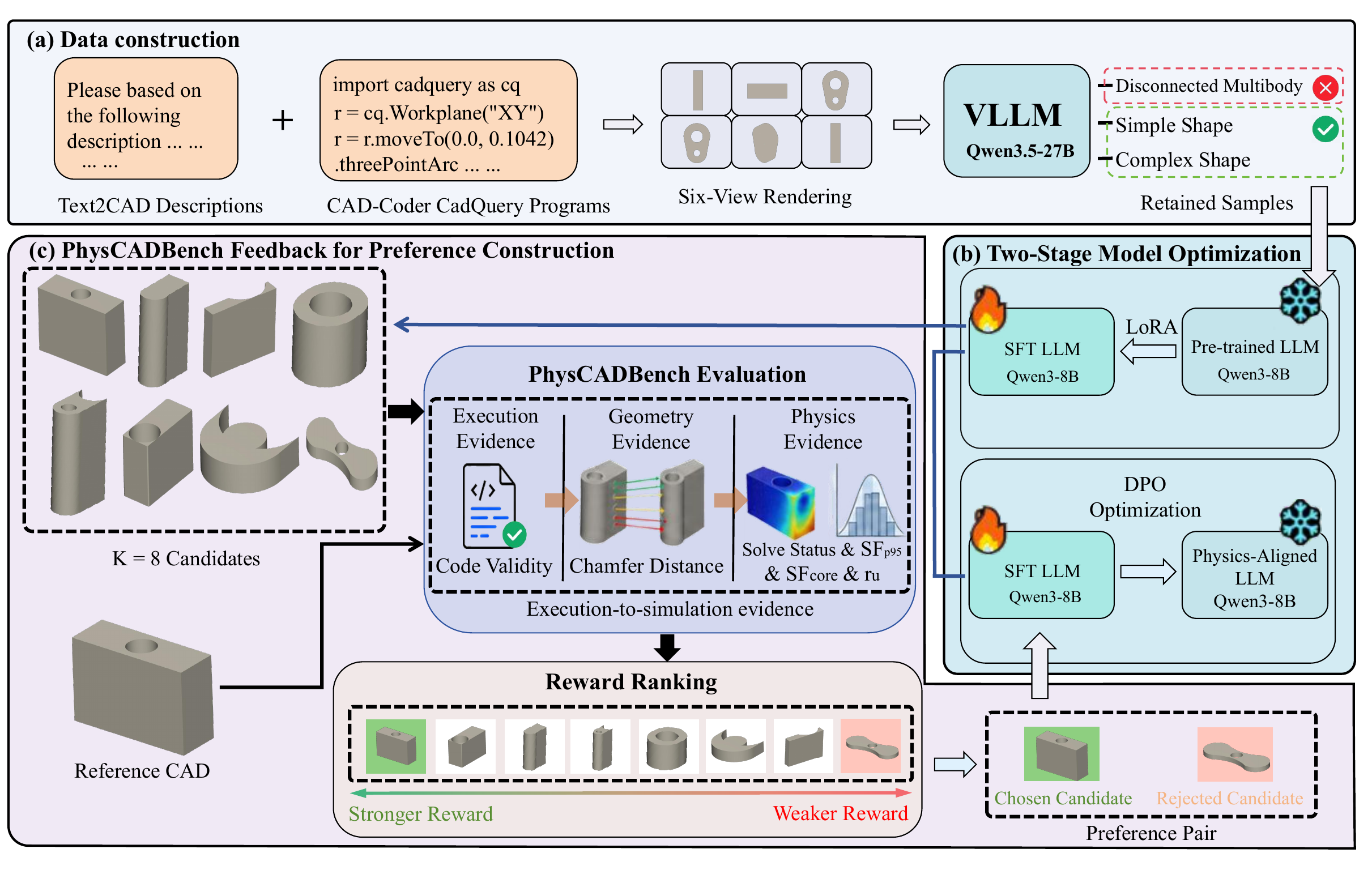}
\par\smallskip\raggedright\small\textbf{Figure 2.} Two-stage PhysCAD training. The supervised model proposes eight programs per prompt for offline evaluation. At most two preference pairs are retained per prompt. Training preference pairs supply the DPO updates; validation pairs are used to monitor the DPO loss.
\end{figure}

\subsubsection*{Stage~1 supervised fine-tuning}

All PhysCAD training configurations used Qwen3-8B as the base model, with thinking disabled. In Stage~1, low-rank adaptation (LoRA) adapters were fine-tuned on the 20,000 training pairs of prompts and reference programs for up to ten epochs at a learning rate of $1\times10^{-4}$.\cite{r53} We applied LoRA to the query, key, value, and output projections in attention and the gate, up, and down projections in the MLP. Training stopped after 4,069 updates. The checkpoint with the lowest validation loss was used for candidate generation and served as both the initialization and the reference policy of Stage~2 (Table~S5).

\noindent\begin{minipage}{\linewidth}
\raggedright\textbf{Table S5.} Training settings for Stage~1 and Stage~2\par\medskip
\centering
\begingroup\setlength{\tabcolsep}{2.8pt}\renewcommand{\arraystretch}{1.25}
\fontsize{10}{12}\selectfont
\begin{tabular*}{\linewidth}{@{\extracolsep{\fill}}lll@{}}\hline
\noalign{\vskip 4pt}\shortstack[l]{Setting} & \shortstack[r]{Stage~1 SFT} & \shortstack[r]{Stage~2 PhysCAD-DPO}\\[3pt]\hline\noalign{\vskip 2pt}
Initialization & Qwen3-8B & Stage~1 SFT\\
Train / validation pairs & 20,000 / 1,000 & 1,655 / 74\\
Learning rate & $1\times10^{-4}$ & $3\times10^{-6}$\\
Epoch budget & 10 & 6\\
Effective batch size & 32 examples & 16 preference pairs\\
Max. training length (tokens) & 2,560 & 2,560\\
Optimizer updates & 4,069 & 624\\
Checkpoint selection & Lowest validation loss & Highest validation JP$_{50}$\\
\hline\end{tabular*}\endgroup
\par\medskip\raggedright\footnotesize Both stages used LoRA (rank 64, alpha 16, dropout 0.05), a cosine schedule with 3\% warm-up, bf16, and gradient checkpointing. DPO ran on two Ascend 910B devices. The selected step need not be the final update. The 74 validation pairs were used for monitoring, not for gradient updates.
\end{minipage}\par

\subsubsection*{Candidate generation and offline evaluation}

For each of the 20,000 training prompts and 1,000 validation prompts, $K=8$ programs were sampled from the Stage~1 model, which yielded 168,000 candidates. A temperature of 0.7 and a top-$p$ value of 0.95 were used for sampling, with a base random seed of 42 and a maximum of 2,048 new tokens per program. Each candidate was evaluated offline with PhysCAD-Bench under the same protocol that is applied at test time.

Because the evaluation of a candidate terminates when execution, solid construction, or meshing fails, the number of finite-element solves is smaller than the number of candidates. The evaluation was performed on a host with 192 logical CPUs. Five groups of 30 simulation workers were used for the training candidates, two groups of 30 for the validation candidates, and 18 workers for the computation of CD.

\subsubsection*{Preference construction}

For a candidate $y$ that is sampled for a prompt with the reference model $y^\star$, the static reward is defined for a solved primary load case as

\begin{equation}\label{eq:5}
R_{\mathrm{SSP}}(y)=
\begin{cases}
1, & \text{if }\mathrm{SSP}(y)=1,\\
0, & \text{if }\mathrm{SSP}(y)=0.
\end{cases}
\end{equation}

The combined reward adds a bounded geometric term,

\begin{equation}\label{eq:6}
R_{\mathrm{SSP+CD}}(y)=R_{\mathrm{SSP}}(y)+\lambda_{\mathrm{CD}}
\max\!\left(0,\,1-\frac{\mathrm{CD}(y,y^\star)\times 10^3}{50}\right),
\end{equation}

where $\lambda_{\mathrm{CD}}$ is the weight of the geometric term. We use a weight of 0.2 in the default configuration. Because the geometric term lies between 0 and 0.2 and the static rewards of the chosen and rejected candidates differ by one, the geometric term can change the order of the pairs but cannot reverse the preference within a pair. The coefficient enters the ranking of the pairs, not the DPO loss.

The candidates of each prompt were paired only if both programs yielded a solution under the same primary load-case type and both CD values were available. A pair was retained only if the chosen candidate satisfied SSP and had a scaled distance $D=\mathrm{CD}\times 10^3\leq 50$, the rejected candidate did not satisfy SSP, and the volume of the chosen candidate was between 70\% and 130\% of the reference volume. No separate limits were imposed on the bounding-box dimensions. Eligible pairs were ranked in decreasing order of the difference in reward between the chosen and rejected candidates. At most two pairs were kept per prompt.

We removed near-duplicate code pairs and excluded duplicate and contradictory preferences. After removal of comments and whitespace, each program was required to contain at least 40 characters, and the code dissimilarity, defined as one minus the \texttt{SequenceMatcher} similarity ratio, was required to be at least 0.02. Each response, together with the formatted prompt, had to fit within 2,560 tokens without truncation.

The volume criterion reduced the number of available training pairs from 18,749 to 7,089 and the number of training prompts from 10,009 to 4,032. To equalize the number of pairs across configurations, 666 prompts shared with the configuration without the volume criterion were retained, and 298 additional prompts were sampled from the same reference load-case strata. The default configuration yielded 1,655 training pairs from 964 prompts and 74 validation pairs from 41 prompts. Only the training pairs were used for gradient updates. Neither the distance nor the volume criterion was used to select the outputs for quantitative evaluation.

\subsubsection*{Stage~2 preference optimization}

In Stage~2, the sigmoid form of DPO was applied to LoRA adapters that were initialized from the Stage~1 checkpoint, and a frozen copy of this checkpoint served as the reference policy $\pi_{\mathrm{ref}}$.\cite{r49} For a prompt $x$ with a chosen candidate $y^+$ and a rejected candidate $y^-$, the loss is

\begin{equation}\label{eq:7}
\mathcal{L}_{\mathrm{DPO}}
=-\mathbb{E}_{(x,y^+,y^-)}\!\left[
\log\sigma\!\left(\beta\!\left[
\log\frac{\pi_{\theta}(y^+\mid x)}{\pi_{\mathrm{ref}}(y^+\mid x)}
-\log\frac{\pi_{\theta}(y^-\mid x)}{\pi_{\mathrm{ref}}(y^-\mid x)}
\right]\right)\right],
\end{equation}

where $\pi_\theta$ denotes the policy being trained, $\sigma$ denotes the logistic function, the expectation is taken over the preference pairs, and $\beta=0.1$. Training was performed for six epochs at a learning rate of $3\times10^{-6}$. Because all rewards are computed before training, the DPO gradient updates require no calls to CadQuery, Gmsh, or CalculiX. The model trained with the default configuration is referred to as PhysCAD-DPO.

\subsection*{Evaluation setup and statistics}

All methods were evaluated on the 1,200 test prompts using the definitions of Pipeline SR, SSP, CD, and JP$_{50}$ given above. This section describes the compared methods, the configurations of the ablation study, and the statistical analysis.

\subsubsection*{Baselines and test evaluation}

Two specialized generators, Text2CAD\cite{r10} and Text-to-CadQuery,\cite{r11} were reproduced and evaluated on the test prompts. Both were trained on the same 20,000 model identifiers and intermediate-level descriptions as PhysCAD. For Text2CAD, the targets were the corresponding native CAD sequences. BERT-large-uncased was used as the text encoder, and the model was trained with a batch size of 16 and the AdamW optimizer at an initial learning rate of $10^{-4}$, with an exponential decay factor of 0.999 per epoch. Of the checkpoints saved at ten-epoch intervals through epoch 70, the one with the highest validation JP$_{50}$ was evaluated. The decoded sequences, of at most 272 positions, were translated into CadQuery without fitting the scale to the test references.

For Text-to-CadQuery, the descriptions served as instructions and the reference CadQuery programs as responses. All parameters of Qwen2.5-7B-Instruct were fine-tuned for two epochs with full-sequence cross-entropy, an effective batch size of 12, and the AdamW optimizer. The learning rate decreased linearly from $5\times 10^{-5}$ to zero. The final checkpoint was evaluated, and the generated programs were executed directly.

Two general-purpose LLMs, GPT-5.6 Luna and DeepSeek Flash, were given the same test prompts together with an instruction to return executable CadQuery code and to assign the final CAD object to a variable named \texttt{r}. Neither model was fine-tuned on the corpus. On 16 December 2026, GPT-5.6 Luna was queried through OFOX (openai/gpt-5.6-luna, reasoning effort set to none) and DeepSeek Flash through the DeepSeek API (deepseek-flash, thinking disabled). The temperature was set to 0 and the response length was limited to 2,048 tokens. Enclosing Markdown code fences were removed without repairing the code.

Greedy decoding was used for Text2CAD, Text-to-CadQuery, and Qwen3-8B. For Qwen3-8B, thinking was disabled and inputs of up to 2,560 tokens were used without truncation. Both Qwen models were allowed up to 2,048 new tokens. For the quantitative comparison, one output per prompt was evaluated for each method. The main DPO evaluation used up to 96 CPU workers for simulation and 24 for CD, with a separate time limit of 60 s per CD calculation.

\subsubsection*{Ablation configurations}

The ablation study varied the training stages and the signal that is used to rank candidate pairs (Tables~2A and 2B). With respect to the training stages, the base model without fine-tuning and the Stage~1 model were evaluated, and, in a control without SFT, the DPO objective was applied directly to the base model. The unadapted model served as the frozen reference in this control. The same 1,655 preference pairs derived from the Stage~1 model were used in both DPO runs.

With respect to the ranking signal, the configurations were constructed from the same candidate pool. In CD-only, two candidates for the same prompt and primary load-case type were compared irrespective of their SSP outcomes, provided that both simulations succeeded. Pairs were ranked by the difference in the geometric term of Eq.~(6), and only positive differences were retained. The maximum relative error in the three bounding-box dimensions was limited to 10\% for the chosen candidate and 15\% for the rejected candidate.

In SSP-only and SSP+CD, the chosen candidate was required to satisfy SSP and attain $D\leq 50$, and the rejected candidate was required not to satisfy SSP. In Open, no additional size constraint was imposed. In Volume, the volume of the chosen candidate was restricted to 70\%--130\% of the reference volume. In SSP-only, pairs were ranked by the static reward difference in Eq.~(5), with ties resolved by a fixed hash. In SSP+CD, the reward difference was computed from Eq.~(6). In a further control under Volume, pairs were ranked by the CD of the chosen candidate alone (Chosen-CD), with smaller distances preferred and ties resolved as in SSP-only.

The number of training pairs was the same in all configurations. Within Open and within Volume, the prompts and the number of pairs per prompt were also the same across rankings. Open and Volume shared 666 training prompts, with 298 unique to each. For each DPO configuration, we selected the checkpoint with the highest JP$_{50}$ in its validation sweep, breaking ties in favor of the earlier checkpoint. SSP-only and SSP+CD were also compared at the same training step.

\subsubsection*{Statistical analysis}

Unless stated otherwise, all rates are proportions of the 1,200 test prompts (simple shapes, n = 420; complex shapes, n = 780). Confidence intervals for proportions are 95\% Wilson score intervals.\cite{r54} Because the Stage~1 model and PhysCAD-DPO were evaluated on the same prompts, differences in SSP-All and JP$_{50}$ were assessed with two-sided exact McNemar tests,\cite{r55} with outcomes paired by prompt identifier. Each configuration was trained once. The tests therefore describe variation across prompts for these runs and do not account for repeated geometries or variation across training seeds. The ablation and sensitivity analyses are exploratory.

% === Results ===
\section*{RESULTS}

\subsection*{Executable CAD programs often fail the static criteria}

We first examined whether existing generators produce programs that satisfy the static criteria. Two specialized generators and two general-purpose LLMs were evaluated on the 1,200 test prompts (Table~1; Figure~3A). The specialized generators, Text2CAD and Text-to-CadQuery, return valid solids for 97.3\% and 97.0\% of the prompts, respectively, and each achieves pipeline success for 1,119 prompts (93.3\%). However, only 706 and 758 outputs, respectively, satisfy SSP. For 34.4\% and 30.1\% of the prompts, the output completes the entire pipeline but does not satisfy the static criteria (Table~S3). The dominant failure mode of both generators therefore arises after solving and remains undetected by an evaluation that stops at executability.

\begin{table}[!htbp]
\begin{minipage}{\linewidth}
\raggedright\textbf{Table 1.} Main benchmark results on 1,200 test prompts\par\medskip
\centering
\begingroup\setlength{\tabcolsep}{2.8pt}\renewcommand{\arraystretch}{1.25}
\fontsize{9}{11}\selectfont
\begin{tabular*}{\linewidth}{@{\extracolsep{\fill}}lrrrrrrrr@{}}\hline
\noalign{\vskip 4pt}\shortstack[l]{Model} & \shortstack[r]{Model\\SR} & \shortstack[r]{Pipeline\\SR} & \shortstack[r]{CD\\success} & \shortstack[r]{CD\\mean} & \shortstack[r]{CD\\median} & \shortstack[r]{SSP-\\All} & \shortstack[r]{SSP-\\Solved} & \shortstack[r]{JP$_{50}$}\\[3pt]\hline\noalign{\vskip 2pt}
Text2CAD & 97.3 & 93.3 & 97.3 & 74.26 & 60.38 & 58.8 & 63.1 & 27.5\\
Text-to-CadQuery & 97.0 & 93.3 & 97.0 & 56.99 & 38.43 & 63.2 & 67.7 & 37.8\\
GPT-5.6 Luna & 91.2 & 87.8 & 91.3 & 67.20 & 51.96 & 67.8 & 77.2 & 34.0\\
DeepSeek Flash & 88.1 & 86.1 & 88.3 & 67.52 & 50.63 & 65.9 & 76.6 & 33.8\\
Stage~1 SFT & 98.3 & 93.7 & 98.3 & 61.92 & 45.42 & 60.0 & 64.1 & 35.0\\
\textbf{PhysCAD-DPO (ours)} & 99.4 & 95.8 & 99.5 & 51.61 & 32.33 & 78.5 & 82.0 & 50.8\\
\hline\end{tabular*}\endgroup
\par\medskip\raggedright\footnotesize Rates are percentages. CD mean and median use valid distances only ($\mathrm{CD}\times10^{3}$; lower is better). CD computation is independent of the modeling gate: a rejected output can still have a surface that can be sampled. JP$_{50}$ requires SSP and $\mathrm{CD}\times10^{3}$ $\leq$ 50.
\end{minipage}
\end{table}

\begin{figure}[!htbp]
\centering
\includegraphics[width=\linewidth]{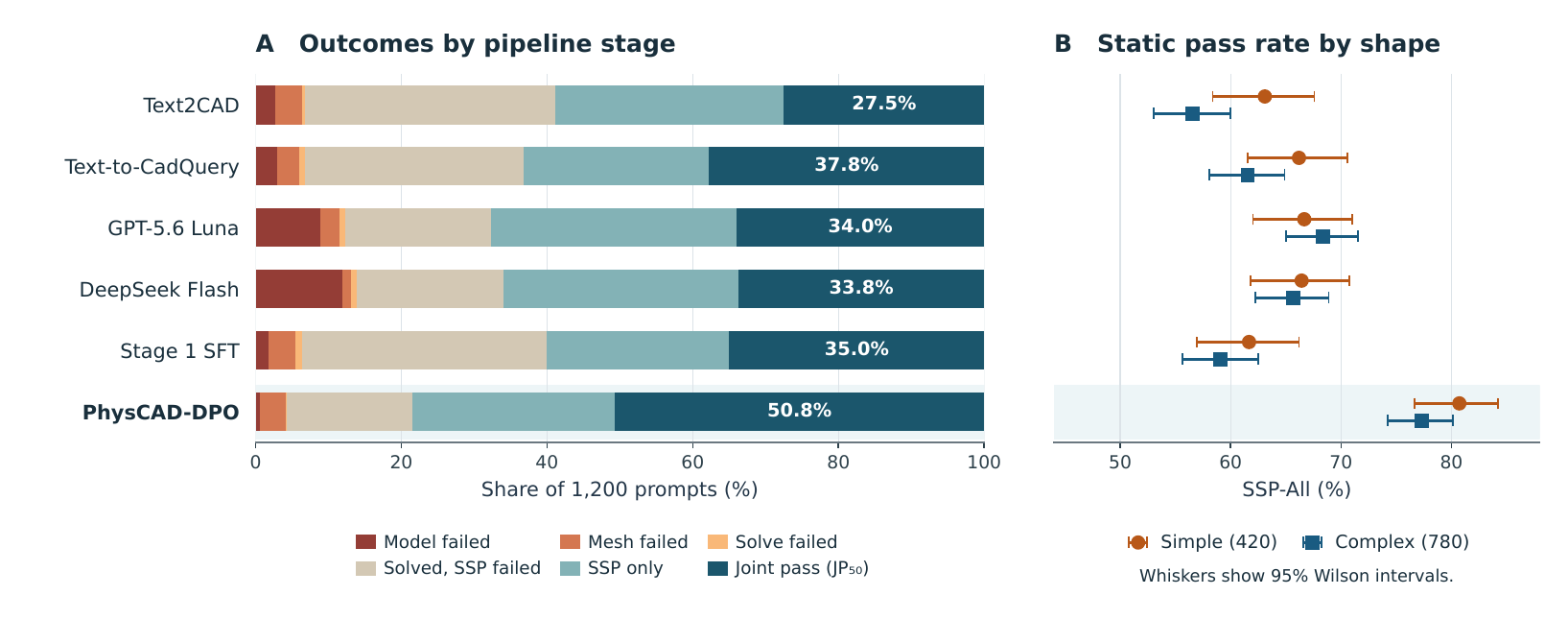}
\par\smallskip\raggedright\small\textbf{Figure 3.} Pipeline outcomes and static reliability. (A) Mutually exclusive outcomes on 1,200 test prompts. Labels indicate joint pass rates. (B) SSP-All by shape complexity, with 95\% Wilson confidence intervals.
\end{figure}

The general-purpose LLMs exhibit a different failure pattern. Modeling failures occur for 8.8\% of the prompts with GPT-5.6 Luna and for 11.9\% with DeepSeek Flash, and the corresponding Pipeline SR values are 87.8\% and 86.1\%. Both models attain a higher SSP-All than the Stage~1 model (67.8\% and 65.9\% vs. 60.0\%). Nevertheless, the corresponding joint pass rates are slightly lower (34.0\% and 33.8\% vs. 35.0\%). A higher static pass rate therefore need not imply closer agreement with the requested geometry.

\begin{table}[!htbp]
\begin{minipage}{\linewidth}
\raggedright\textbf{Table S3.} Mutually exclusive outcomes for each generator\par\medskip
\centering
\begingroup\setlength{\tabcolsep}{2.8pt}\renewcommand{\arraystretch}{1.25}
\fontsize{9}{11}\selectfont
\begin{tabular*}{\linewidth}{@{\extracolsep{\fill}}lrrrrrr@{}}\hline
\noalign{\vskip 4pt}\shortstack[l]{Model} & \shortstack[r]{Model\\failed} & \shortstack[r]{Mesh\\failed} & \shortstack[r]{Solve\\failed} & \shortstack[r]{Solved;\\SSP failed} & \shortstack[r]{SSP passed;\\JP$_{50}$ failed} & \shortstack[r]{JP$_{50}$\\passed}\\[3pt]\hline\noalign{\vskip 2pt}
Text2CAD & 2.8 & 3.6 & 0.4 & 34.4 & 31.3 & 27.5\\
Text-to-CadQuery & 3.0 & 3.0 & 0.8 & 30.1 & 25.4 & 37.8\\
GPT-5.6 Luna & 8.8 & 2.7 & 0.8 & 20.0 & 33.8 & 34.0\\
DeepSeek Flash & 11.9 & 1.2 & 0.8 & 20.2 & 32.2 & 33.8\\
Stage~1 SFT & 1.8 & 3.7 & 0.9 & 33.7 & 25.0 & 35.0\\
PhysCAD-DPO (ours) & 0.6 & 3.5 & 0.2 & 17.3 & 27.8 & 50.8\\
\hline\end{tabular*}\endgroup
\par\medskip\raggedright\footnotesize Each row with results partitions all 1,200 prompts (\%). The last two columns distinguish outputs that pass SSP but have a missing or above-threshold CD from those that also meet the geometric criterion.
\end{minipage}
\end{table}

\clearpage
Geometric similarity alone does not distinguish these behaviors. Text-to-CadQuery attains the lowest median scaled CD among the four external baselines (38.43), yet 30.1\% of its outputs are solved without satisfying SSP. The distinction is also apparent when two checkpoints of Text2CAD are compared. The checkpoint with the lowest validation cross-entropy satisfies SSP on 969 prompts but attains joint pass on only 319. Selection by validation JP$_{50}$ reduces the median scaled CD from 78.70 to 60.38 and increases the number of joint passes to 330 despite the lower SSP-All.

For Text2CAD, part of the discrepancy with the reference geometry precedes generation. When the native reference sequences of 100 validation prompts were decoded and translated into CadQuery, the mean and median scaled CD with respect to the corresponding reference programs were 32.26 and 6.86. These distances reflect differences in representation, quantization, and translation.

The sensitivity of SSP to mesh refinement was examined on 100 validation references, 20 for each primary load case. Halving the target element sizes increased the median element count by a factor of 4.19 among the 98 parts solved at both resolutions. The SSP decision was unchanged for 91 of these parts. Six changed from pass to fail and one from fail to pass. Because the boundary nodes were reassigned after meshing, the centroid of the loaded nodes moved by more than 2\% of the longest side in 31 cases. The comparison therefore measures the sensitivity of the complete protocol rather than stress convergence under fixed boundary conditions. With eight workers on a four-socket Kunpeng-920 host (48 cores per socket), the mean times per call for these 100 parts at the original resolution were 0.116 s for CAD execution, 0.543 s for meshing, and 0.123 s for solving and parsing the results.

\subsection*{Simulation-derived preferences improve static reliability across shape complexity}

We next examined whether preference pairs derived from simulation outcomes improve static reliability. PhysCAD-DPO reaches an SSP-All of 78.5\% (95\% confidence interval [CI], 76.1\%--80.7\%), compared with 60.0\% (57.2\%--62.7\%) for the Stage~1 model (Table~1). The corresponding difference is 18.5 percentage points. Of the 1,200 prompts, 322 yield an SSP pass for PhysCAD-DPO but not for the Stage~1 model, whereas the reverse holds for 100 prompts (paired $P<0.001$).

The gain arises mainly after solving. The number of outputs that are solved without satisfying SSP decreases from 404 to 207 out of 1,200, and SSP-Solved increases from 64.1\% to 82.0\% (Figure~3A; Table~S3). By contrast, Pipeline SR increases only from 93.7\% to 95.8\%.

The gain is not confined to simple shapes (Figure~3B and Table~S2). On simple shapes, SSP-All increases from 61.7\% (95\% CI, 56.9\%--66.2\%) for the Stage~1 model to 80.7\% (76.7\%--84.2\%) for PhysCAD-DPO. On complex shapes, SSP-All increases from 59.1\% (55.6\%--62.5\%) to 77.3\% (74.2\%--80.1\%). The number of joint passes increases from 169 to 218 for simple shapes and from 251 to 391 for complex shapes.

\noindent\begin{minipage}{\linewidth}
\raggedright\textbf{Table S2.} Results by shape complexity\par\medskip
\centering
\begingroup\setlength{\tabcolsep}{2.8pt}\renewcommand{\arraystretch}{1.25}
\fontsize{9}{11}\selectfont
\begin{tabular*}{\linewidth}{@{\extracolsep{\fill}}llrrrrrrr@{}}\hline
\noalign{\vskip 4pt}\shortstack[l]{Model} & \shortstack[r]{Group} & \shortstack[r]{Pipeline\\SR} & \shortstack[r]{CD\\success} & \shortstack[r]{CD\\mean} & \shortstack[r]{CD\\median} & \shortstack[r]{SSP-\\All} & \shortstack[r]{SSP-\\Solved} & \shortstack[r]{Mean\\$\mathrm{SF}_{p95}$}\\[3pt]\hline\noalign{\vskip 2pt}
Text2CAD & Simple & 96.2 & 98.3 & 73.81 & 61.17 & 63.1 & 65.6 & 2.90\\
 & Complex & 91.7 & 96.7 & 74.50 & 59.52 & 56.5 & 61.7 & 2.83\\
\hline
Text-to-CadQuery & Simple & 90.7 & 93.6 & 60.13 & 41.08 & 66.2 & 73.0 & 2.93\\
 & Complex & 94.6 & 98.8 & 55.39 & 37.63 & 61.5 & 65.0 & 2.93\\
\hline
GPT-5.6 Luna & Simple & 86.4 & 89.3 & 65.30 & 47.15 & 66.7 & 77.1 & 3.60\\
 & Complex & 88.5 & 92.4 & 68.19 & 53.00 & 68.3 & 77.2 & 3.36\\
\hline
DeepSeek Flash & Simple & 86.9 & 88.3 & 63.19 & 46.85 & 66.4 & 76.4 & 3.36\\
 & Complex & 85.6 & 88.2 & 69.85 & 52.08 & 65.6 & 76.6 & 3.43\\
\hline
Stage~1 SFT & Simple & 96.2 & 99.0 & 58.81 & 37.70 & 61.7 & 64.1 & 2.73\\
 & Complex & 92.3 & 97.9 & 63.61 & 48.53 & 59.1 & 64.0 & 3.11\\
\hline
PhysCAD-DPO (ours) & Simple & 96.4 & 99.8 & 47.61 & 27.38 & 80.7 & 83.7 & 3.09\\
 & Complex & 95.4 & 99.4 & 53.77 & 34.21 & 77.3 & 81.0 & 3.32\\
\hline\end{tabular*}\endgroup
\par\medskip\raggedright\footnotesize Simple: 420 prompts. Complex: 780 prompts. Rates are percentages; $\mathrm{CD}\times10^{3}$ is summarized over valid distances. Mean $\mathrm{SF}_{p95}$ is computed only among outputs with a solved primary load case; unsolved cases are not assigned a zero safety factor.
\end{minipage}\par

The gain is not achieved at the expense of geometry consistency as measured by CD. On the full test split, PhysCAD-DPO attains a mean scaled CD of 51.61 and a median of 32.33, both lower than those of the Stage~1 model (61.92 and 45.42). The share of outputs that satisfy SSP with $\mathrm{CD}\times 10^3\leq 50$ increases from 35.0\% to 50.8\% (296 gains and 107 losses; paired $P<0.001$). When the primary load-case type was fixed to that of the reference model, the number of joint passes increased from 436 to 606. The load magnitudes and boundary regions still depended on the generated geometry.

A lower CD does not, however, imply that less material is used. Among outputs that satisfy SSP, the median ratio of generated to reference volume is 1.28 for the Stage~1 model and 1.73 for PhysCAD-DPO. When the generated volume is additionally required to be within 30\% of the reference volume, the number of joint passes increases from 154 to 215 out of 1,200. Some descriptions leave wall thickness or internal dimensions unspecified. In the example in Figure~4 (row 3), the description specifies the outer dimensions and a central opening but not the inner diameter. Both the Stage~1 model and PhysCAD-DPO preserve the stated dimensions and the opening. The PhysCAD-DPO tube has a thicker wall and satisfies SSP, whereas the Stage~1 tube does not.

\begin{figure}[!p]
\centering\includegraphics[width=\linewidth,height=.764\textheight,keepaspectratio]{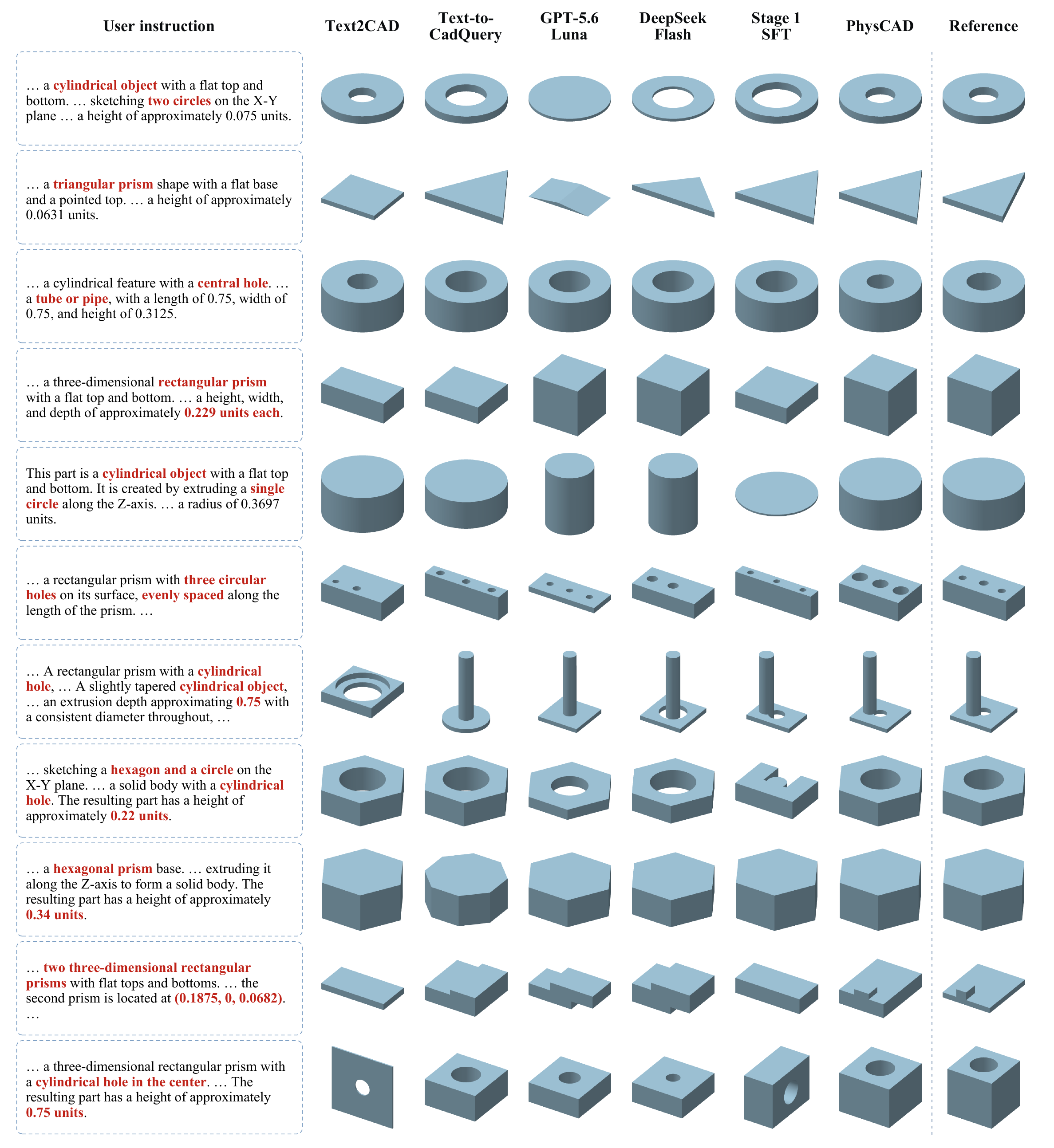}
\par\smallskip\raggedright\small%
\textbf{Figure 4.} Qualitative comparison of generated geometry. Red text highlights prompt details. One output is shown per model for each prompt. The Text2CAD output in row 6 failed a separate CAD validity check. The DeepSeek Flash output in row 7 contains two solids. Shapes are scaled independently.
\end{figure}

\subsection*{The two training stages contribute differently to static reliability}

We then examined which components of the training procedure account for the gain (Table~2A). The base model without fine-tuning reaches a Pipeline SR of 12.9\% and an SSP-All of 9.3\%. Applying DPO directly to the base model changes these values to 12.8\% and 9.8\%, respectively. Both models produce accepted solids for only 158 of the 1,200 prompts, and the number of joint passes increases from 56 to 63. By contrast, Stage~1 alone yields 420 joint passes, and the two stages together yield 609.

\begin{table}[!htbp]
\begin{minipage}{\linewidth}
\raggedright\textbf{Table 2A.} Training-stage ablation\par\medskip
\centering
\begingroup\setlength{\tabcolsep}{2.8pt}\renewcommand{\arraystretch}{1.25}
\fontsize{9}{11}\selectfont
\begin{tabular*}{\linewidth}{@{\extracolsep{\fill}}lrrrrrrrr@{}}\hline
\noalign{\vskip 4pt}\shortstack[l]{Model} & \shortstack[r]{Model\\SR} & \shortstack[r]{Pipeline\\SR} & \shortstack[r]{CD\\success} & \shortstack[r]{CD\\mean} & \shortstack[r]{CD\\median} & \shortstack[r]{SSP-\\All} & \shortstack[r]{SSP-\\Solved} & \shortstack[r]{JP$_{50}$}\\[3pt]\hline\noalign{\vskip 2pt}
Base (zero-shot) & 13.2 & 12.9 & 13.2 & 65.41 & 53.89 & 9.3 & 72.3 & 4.7\\
DPO from base & 13.2 & 12.8 & 13.2 & 65.83 & 52.31 & 9.8 & 76.6 & 5.3\\
Stage~1 SFT & 98.3 & 93.7 & 98.3 & 61.92 & 45.42 & 60.0 & 64.1 & 35.0\\
\textbf{PhysCAD-DPO (ours)} & 99.4 & 95.8 & 99.5 & 51.61 & 32.33 & 78.5 & 82.0 & 50.8\\
\hline\end{tabular*}\endgroup
\par\medskip\raggedright\footnotesize Rates are percentages; $\mathrm{CD}\times10^{3}$ is summarized over valid outputs. Each configuration uses the same 1,200 prompts. DPO from base uses the same preference pairs as PhysCAD-DPO but starts from Qwen3-8B without supervised fine-tuning.
\end{minipage}
\end{table}

\clearpage
Next, the ranking signal was varied (Table~2B). Ranking by the geometric term alone (CD-only) increases SSP-All from 60.0\% to 64.5\%, whereas ranking by the static reward alone under the volume constraint (SSP-only Volume) increases it to 77.6\%. The default configuration reaches 78.5\%. Under SSP-only Volume, the chosen program has a lower CD than the rejected program in 1,273 of 1,655 pairs (76.9\%). Adding CD to the ranking changes 803 of the 1,655 pairs across 589 prompts. The median scaled CD decreases from 2.02 to 1.63 for chosen programs and increases from 10.67 to 17.35 for rejected programs. The chosen program is closer to the reference in 1,486 pairs (89.8\%) under SSP+CD and in 1,374 pairs (83.0\%) under Chosen-CD.

\begin{table}[!htbp]
\begin{minipage}{\linewidth}
\raggedright\textbf{Table 2B.} Test results for different training-pair construction rules on 1,200 test prompts\par\medskip
\centering
\begingroup\setlength{\tabcolsep}{2.8pt}\renewcommand{\arraystretch}{1.25}
\fontsize{9}{11}\selectfont
\begin{tabular*}{\linewidth}{@{\extracolsep{\fill}}lrrrrrrr@{}}\hline
\noalign{\vskip 4pt}\shortstack[l]{Ranking} & \shortstack[r]{Pairs} & \shortstack[r]{Chosen\\CD} & \shortstack[r]{Test CD\\mean} & \shortstack[r]{Pipeline\\SR} & \shortstack[r]{SSP-\\All} & \shortstack[r]{SSP-\\Solved} & \shortstack[r]{JP$_{50}$}\\[3pt]\hline\noalign{\vskip 2pt}
CD-only & 1,655 & 1.23 & 57.03 & 95.3 & 64.5 & 67.7 & 40.1\\
SSP-only, Open & 1,655 & 2.78 & 51.52 & 96.5 & 76.3 & 79.0 & 50.3\\
SSP+CD, Open & 1,655 & 1.73 & 52.36 & 97.3 & 79.0 & 81.2 & 50.0\\
SSP-only, Volume & 1,655 & 2.02 & 50.58 & 96.2 & 77.6 & 80.7 & 51.3\\
Chosen-CD, Volume & 1,655 & 1.51 & 51.07 & 96.5 & 79.2 & 82.0 & 50.3\\
\textbf{SSP+CD, Volume (ours)} & 1,655 & 1.63 & 51.61 & 95.8 & 78.5 & 82.0 & 50.8\\
\hline\end{tabular*}\endgroup
\par\medskip\raggedright\footnotesize Pairs count training pairs only. Chosen CD is the median scaled CD of preferred training programs. Test CD is the mean over valid outputs. Chosen-CD ranks pairs by the preferred program's CD; SSP+CD uses both programs.
\end{minipage}
\end{table}

The numbers of joint passes on the validation set were 509 for SSP-only Volume, 486 for Chosen-CD Volume, and 496 for SSP+CD Volume. On the test split, SSP+CD yielded 11 more static passes but seven fewer joint passes than SSP-only (97 gains and 104 losses for joint pass). Chosen-CD yielded the most static passes of the three (950), but the fewest joint passes (603). At the same training step, the respective counts for SSP-only and SSP+CD are 941 and 942 static passes and 614 and 609 joint passes.

\subsection*{Geometric mismatch accounts for most remaining failures of PhysCAD-DPO}

Modeling, meshing, and solving failures together account for 51 of the 1,200 prompts, and a further 207 outputs are solved without satisfying SSP (Figure~3A and Table~S3). The largest remaining category consists of outputs that satisfy SSP but do not meet the geometric criterion (333 of 1,200).

% === Discussion ===
\section*{DISCUSSION}

This study rests on a single idea: one static-simulation pipeline can serve as both the criterion for evaluating Text-to-CAD generation and the source of the signal for training it. As a criterion, the pipeline shows that the properties on which Text-to-CAD models are usually compared do not determine whether a generated part satisfies the static criteria. Specialized generators produce valid, meshable, and solvable geometry for most prompts, yet 30.1\%--34.4\% of their outputs are solved without satisfying SSP. As a source of supervision, the same pipeline yields outcomes that can be reused for training. With 1,655 preference pairs computed offline, SSP-All increases by 18.5 percentage points over the Stage~1 model, with no simulator call during gradient updates. The number of outputs that are solved without satisfying SSP decreases from 404 to 207, and the number of joint passes increases from 420 to 609.

The training procedure belongs to a family of methods that refine a supervised CAD generator with feedback. CADFusion alternates sequential learning with a visual-feedback stage,\cite{r13} CAD-Coder follows SFT with reinforcement learning on a geometric reward based on CD,\cite{r12} and cadrille applies reinforcement learning with programmatic feedback.\cite{r27} Outside CAD, DSO aligns 3D generators with stability feedback from a non-differentiable simulator,\cite{r44} and related methods enforce static equilibrium or self-support for generated 3D assets.\cite{r45,r46} In the present work, the feedback consists of stress- and displacement-based outcomes of finite-element analysis, and the object of optimization is a parametric CAD program rather than a mesh or an implicit representation. We do not claim that the combination of SFT and preference optimization is new, and we neither compared offline DPO with online reinforcement learning nor included CAD-Coder and cadrille as baselines. With respect to evaluation, recent benchmarks test executable geometric requirements, industrial program reasoning, multimodal reconstruction, graded complexity, and assembly structure.\cite{r33,r34,r35,r36,r37} PhysCAD-Bench is complementary to these benchmarks: it does not test requirement satisfaction or assemblies, but it adds meshing and solving reachability and static criteria.

The ablation study limits what can be attributed to the physical signal. Preferences ranked by the geometric term alone increase SSP-All by 4.5 percentage points, compared with 18.5 percentage points for the default configuration. The two configurations differ, however, in the conditions for retaining a pair and in the prompts represented in the training data. Conversely, ranking by the static reward alone does not remove all geometric information from the preferences. SSP-only Volume reduced the median scaled CD from 45.42 after supervised fine-tuning to 30.70. Even under SSP-only ranking, the chosen program had to meet both the distance and volume criteria. It was closer to the reference than the rejected program in 76.9\% of the training pairs. Adding the geometric term to the static reward increased this proportion to 89.8\% but did not improve the joint pass rate on the test set. At the same training step, the two rankings differed by one static pass and five joint passes out of 1,200. Among the three Volume configurations, Chosen-CD achieved the highest SSP-All (79.2\%) and SSP-only the highest joint pass rate (51.3\%). We use SSP+CD as the default because it compares the geometric fidelity of both programs when the static reward differences are equal. This ranking did not give the highest test rate on either criterion.

Several limitations qualify these conclusions. First, the protocol is a setting for comparison and not a design specification. It uses a single material, benchmark-defined loads, and conventional thresholds for the safety factor and the displacement. Dynamics, fatigue, thermal effects, contact, assemblies, and manufacturability are not covered. Second, the primary load case is assigned from the geometry of each evaluated model, so that an output and the corresponding reference may be assessed under different cases. Fixing the load-case type does not fix the external forces. Third, normalizing the two shapes independently makes CD insensitive to a uniform change in scale. When the description leaves the wall thickness unspecified, a thicker section may improve static reliability while preserving the stated dimensions and required features. Finally, we examined some test results during development, although DPO checkpoints were selected on the validation set. Each configuration was trained once, so the comparisons do not establish robustness across training runs.

These limitations define the next steps. Future work should compare predictions under identical external loads and prescribed interfaces, assess feature dimensions explicitly requested in the text, and repeat training with multiple random seeds. Extending the protocol to further load types, materials, prompt levels, and base models would show how far the present findings transfer. In conclusion, PhysCAD uses one static-simulation pipeline in two roles. As the basis of PhysCAD-Bench, the pipeline provides a reproducible measure of whether generated CAD programs satisfy static criteria. As the source of offline preference pairs, it provides supervision for a discrete CAD program generator without simulator calls during gradient updates. Within the scope of the present protocol, simulation outcomes can therefore be incorporated into both the evaluation and the training of Text-to-CAD models.

% === AI disclosure ===
\section*{\raggedright DECLARATION OF GENERATIVE AI AND AI-ASSISTED TECHNOLOGIES IN THE WRITING PROCESS}
The authors used OpenAI Codex to assist with manuscript preparation, language editing, and conversion to \LaTeX.

% === References ===


\section*{REFERENCES}
\begin{thebibliography}{59}\raggedright\setlength{\itemsep}{0.13em}

\bibitem{r01} Willis K.D.D., Pu Y., Luo J. et~al. (2021). Fusion 360 Gallery: A dataset and environment for programmatic CAD construction from human design sequences. \textit{ACM Trans. Graph.} \textbf{40}:1--24. DOI: \href{https://doi.org/10.1145/3450626.3459818}{\nolinkurl{10.1145/3450626.3459818}}.

\bibitem{r02} Koch S., Matveev A., Jiang Z. et~al. (2019). ABC: A big CAD model dataset for geometric deep learning. In Proceedings of the IEEE/CVF Conference on Computer Vision and Pattern Recognition (CVPR). pp. 9593--9603. DOI: \href{https://doi.org/10.1109/CVPR.2019.00983}{\nolinkurl{10.1109/CVPR.2019.00983}}.

\bibitem{r03} Seff A., Zhou W., Richardson N. et~al. (2022). Vitruvion: A generative model of parametric CAD sketches. In International Conference on Learning Representations (ICLR). DOI: \href{https://doi.org/10.48550/arXiv.2109.14124}{\nolinkurl{10.48550/arXiv.2109.14124}}.

\bibitem{r04} Regenwetter L., Nobari A.H. and Ahmed F. (2022). Deep generative models in engineering design: A review. \textit{J. Mech. Des.} \textbf{144}:071704. DOI: \href{https://doi.org/10.1115/1.4053859}{\nolinkurl{10.1115/1.4053859}}.

\bibitem{r05} Makatura L., Foshey M., Wang B. et~al. (2024). How can large language models help humans in design and manufacturing? Part 1: Elements of the LLM-enabled computational design and manufacturing pipeline. \textit{Harvard Data Sci. Rev.} \textbf{Special Issue 5}. DOI: \href{https://doi.org/10.1162/99608f92.cc80fe30}{\nolinkurl{10.1162/99608f92.cc80fe30}}.

\bibitem{r06} Picard C., Edwards K.M., Doris A.C. et~al. (2025). From concept to manufacturing: Evaluating vision-language models for engineering design. \textit{Artif. Intell. Rev.} \textbf{58}:288. DOI: \href{https://doi.org/10.1007/s10462-025-11290-y}{\nolinkurl{10.1007/s10462-025-11290-y}}.

\bibitem{r07} Ni B. and Buehler M.J. (2024). MechAgents: Large language model multi-agent collaborations can solve mechanics problems, generate new data, and integrate knowledge. \textit{Extreme Mech. Lett.} \textbf{67}:102131. DOI: \href{https://doi.org/10.1016/j.eml.2024.102131}{\nolinkurl{10.1016/j.eml.2024.102131}}.

\bibitem{r08} Wu R., Xiao C. and Zheng C. (2021). DeepCAD: A deep generative network for computer-aided design models. In Proceedings of the IEEE/CVF International Conference on Computer Vision (ICCV). pp. 6752--6762. DOI: \href{https://doi.org/10.1109/ICCV48922.2021.00670}{\nolinkurl{10.1109/ICCV48922.2021.00670}}.

\bibitem{r09} Xu X., Willis K.D.D., Lambourne J.G. et~al. (2022). SkexGen: Autoregressive generation of CAD construction sequences with disentangled codebooks. In Proceedings of the 39th International Conference on Machine Learning vol. 162 of \textit{Proceedings of Machine Learning Research}. pp. 24698--24724.

\bibitem{r10} Khan M.S., Sinha S., Sheikh T.U. et~al. (2024). Text2CAD: Generating sequential CAD designs from beginner-to-expert level text prompts. In Advances in Neural Information Processing Systems 37. pp. 7552--7579. DOI: \href{https://doi.org/10.52202/079017-0242}{\nolinkurl{10.52202/079017-0242}}.

\bibitem{r11} Xie H. and Ju F. (2026). Text-to-CadQuery: Automating CAD model generation from text with scalable large language models. \textit{IEEE Trans. Autom. Sci. Eng.} DOI: \href{https://doi.org/10.1109/TASE.2026.3756050}{\nolinkurl{10.1109/TASE.2026.3756050}}.

\bibitem{r12} Guan Y., Wang X., Xing X. et~al. (2025). CAD-Coder: Text-to-CAD generation with chain-of-thought and geometric reward. In Advances in Neural Information Processing Systems 38. pp. 66550--66574. DOI: \href{https://doi.org/10.52202/085713-1999}{\nolinkurl{10.52202/085713-1999}}.

\bibitem{r13} Wang R., Yuan Y., Sun S. et~al. (2025). Text-to-CAD generation through infusing visual feedback in large language models. In Proceedings of the 42nd International Conference on Machine Learning vol. 267 of \textit{Proceedings of Machine Learning Research}. pp. 65326--65345.

\bibitem{r14} Xu J., Wang C., Zhao Z. et~al. (2024). CAD-MLLM: Unifying multimodality-conditioned CAD generation with MLLM. Preprint at arXiv. DOI: \href{https://doi.org/10.48550/arXiv.2411.04954}{\nolinkurl{10.48550/arXiv.2411.04954}}.

\bibitem{r15} Khan M.S., Dupont E., Ali S.A. et~al. (2024). CAD-SIGNet: CAD language inference from point clouds using layer-wise sketch instance guided attention. In Proceedings of the IEEE/CVF Conference on Computer Vision and Pattern Recognition (CVPR). pp. 4713--4722. DOI: \href{https://doi.org/10.1109/CVPR52733.2024.00451}{\nolinkurl{10.1109/CVPR52733.2024.00451}}.

\bibitem{r16} Rukhovich D., Dupont E., Mallis D. et~al. (2025). CAD-Recode: Reverse engineering CAD code from point clouds. In Proceedings of the IEEE/CVF International Conference on Computer Vision (ICCV). pp. 9801--9811. DOI: \href{https://doi.org/10.1109/ICCV51701.2025.00914}{\nolinkurl{10.1109/ICCV51701.2025.00914}}.

\bibitem{r17} Chen C., Wei J., Chen T. et~al. (2025). CADCrafter: Generating computer-aided design models from unconstrained images. In Proceedings of the IEEE/CVF Conference on Computer Vision and Pattern Recognition (CVPR). pp. 11073--11082. DOI: \href{https://doi.org/10.1109/CVPR52734.2025.01034}{\nolinkurl{10.1109/CVPR52734.2025.01034}}.

\bibitem{r18} Wang S., Chen C., Le X. et~al. (2025). CAD-GPT: Synthesising CAD construction sequence with spatial reasoning-enhanced multimodal LLMs. \textit{Proc. AAAI Conf. Artif. Intell.} \textbf{39}:7880--7888. DOI: \href{https://doi.org/10.1609/aaai.v39i8.32849}{\nolinkurl{10.1609/aaai.v39i8.32849}}.

\bibitem{r19} Zhang Z., Sun S., Wang W. et~al. (2025). FlexCAD: Unified and versatile controllable CAD generation with fine-tuned large language models. In International Conference on Learning Representations (ICLR). DOI: \href{https://doi.org/10.48550/arXiv.2411.05823}{\nolinkurl{10.48550/arXiv.2411.05823}}.

\bibitem{r20} Li J., Ma W., Li X. et~al. (2025). CAD-Llama: Leveraging large language models for computer-aided design parametric 3D model generation. In Proceedings of the IEEE/CVF Conference on Computer Vision and Pattern Recognition (CVPR). pp. 18563--18573. DOI: \href{https://doi.org/10.1109/CVPR52734.2025.01730}{\nolinkurl{10.1109/CVPR52734.2025.01730}}.

\bibitem{r21} Doris A.C., Alam M.F., Heyrani~Nobari A. et~al. (2026). CAD-Coder: An open-source vision-language model for computer-aided design code generation. \textit{J. Mech. Des.} \textbf{148}:071702. DOI: \href{https://doi.org/10.1115/1.4071305}{\nolinkurl{10.1115/1.4071305}}.

\bibitem{r22} Sun Y., Li X. and Sha Z. (2025). Large language models for computer-aided design fine tuned: Dataset and experiments. \textit{J. Mech. Des.} \textbf{147}:041710. DOI: \href{https://doi.org/10.1115/1.4067713}{\nolinkurl{10.1115/1.4067713}}.

\bibitem{r23} Alrashedy K., Tambwekar P., Zaidi Z.H. et~al. (2025). Generating CAD code with vision-language models for 3D designs. In International Conference on Learning Representations (ICLR). DOI: \href{https://doi.org/10.48550/arXiv.2410.05340}{\nolinkurl{10.48550/arXiv.2410.05340}}.

\bibitem{r24} Mallis D., Karadeniz A.S., Cavada S. et~al. (2025). CAD-Assistant: Tool-augmented VLLMs as generic CAD task solvers. In Proceedings of the IEEE/CVF International Conference on Computer Vision (ICCV). pp. 7284--7294. DOI: \href{https://doi.org/10.1109/ICCV51701.2025.00684}{\nolinkurl{10.1109/ICCV51701.2025.00684}}.

\bibitem{guo2026plan} Guo Q., Dai G., Liu Z. et~al. (2026). Plan then Act: Bi-level CAD command sequence generation. In International Conference on Learning Representations (ICLR). \url{https://openreview.net/forum?id=LhE03r8X8z}.

\bibitem{gong2026graph} Gong S., Peng W., Chen H. et~al. (2026). Learning hierarchical and geometry-aware graph representations for Text-to-CAD. In International Conference on Learning Representations (ICLR). \url{https://openreview.net/forum?id=oKMomThD6n}.

\bibitem{r25} Niu K., Yu H., Chen Z. et~al. (2026). From intent to execution: Multimodal chain-of-thought reinforcement learning for precise CAD code generation. \textit{Proc. AAAI Conf. Artif. Intell.} \textbf{40}:8160--8167. DOI: \href{https://doi.org/10.1609/aaai.v40i10.37763}{\nolinkurl{10.1609/aaai.v40i10.37763}}.

\bibitem{r26} Li J., Luo Y., Lou Y. et~al. (2026). ReCAD: Reinforcement learning enhanced parametric CAD model generation with vision-language models. \textit{Proc. AAAI Conf. Artif. Intell.} \textbf{40}:6190--6198. DOI: \href{https://doi.org/10.1609/aaai.v40i8.37544}{\nolinkurl{10.1609/aaai.v40i8.37544}}.

\bibitem{r27} Kolodiazhnyi M., Tarasov D., Zhemchuzhnikov D. et~al. (2026). cadrille: Multi-modal CAD reconstruction with reinforcement learning. In International Conference on Learning Representations (ICLR). \url{https://openreview.net/forum?id=w2tnhhMbXv}

\bibitem{r28} Pyatov V., Bobrovskikh G., Galochkin S. et~al. (2026). CADFS: A big CAD program dataset and framework for computer-aided design with large language models. In Proceedings of the IEEE/CVF Conference on Computer Vision and Pattern Recognition (CVPR), pp. 10176--10186.

\bibitem{r29} Jing Q., Lu H., Huang S. et~al. (2026). Req2CAD: Bridging functional requirements and parametric CAD models to support conceptual 3D design. In Proceedings of the 2026 CHI Conference on Human Factors in Computing Systems. pp. 1--25. DOI: \href{https://doi.org/10.1145/3772318.3791949}{\nolinkurl{10.1145/3772318.3791949}}.

\bibitem{r30} Fan H., Su H. and Guibas L. (2017). A point set generation network for 3D object reconstruction from a single image. In Proceedings of the IEEE Conference on Computer Vision and Pattern Recognition (CVPR). pp. 2463--2471. DOI: \href{https://doi.org/10.1109/CVPR.2017.264}{\nolinkurl{10.1109/CVPR.2017.264}}.

\bibitem{r31} Achlioptas P., Diamanti O., Mitliagkas I. et~al. (2018). Learning representations and generative models for 3D point clouds. In Proceedings of the 35th International Conference on Machine Learning vol.~80 of \textit{Proceedings of Machine Learning Research}. pp. 40--49.

\bibitem{r32} Du Y., Chen S., Zan W. et~al. (2024). BlenderLLM: Training large language models for computer-aided design with self-improvement. Preprint at arXiv. DOI: \href{https://doi.org/10.48550/arXiv.2412.14203}{\nolinkurl{10.48550/arXiv.2412.14203}}.

\bibitem{chen2026learning} Chen T., Lin J., Yang Z. et~al. (2026). Learning spatial-temporal coherent correlations for speech-preserving facial expression manipulation. \textit{IEEE Trans. Pattern Anal. Mach. Intell.} \textbf{48}:10460--10475. DOI: \href{https://doi.org/10.1109/TPAMI.2026.3687518}{\nolinkurl{10.1109/TPAMI.2026.3687518}}.

\bibitem{yang2026agentic} Yang Z., Lin H., Xu Z. et~al. (2026). Agentic Designer: Progressive multi-agent collaboration for structure-aware interior layout generation. \textit{IEEE Trans. Pattern Anal. Mach. Intell.} \textbf{48}:14266--14280. DOI: \href{https://doi.org/10.1109/TPAMI.2026.3711762}{\nolinkurl{10.1109/TPAMI.2026.3711762}}.

\bibitem{r33} Mallis D., Wang M., Karadeniz A.S. et~al. (2026). Text-to-CAD evaluation with CADTests. Preprint at arXiv. DOI: \href{https://doi.org/10.48550/arXiv.2605.07807}{\nolinkurl{10.48550/arXiv.2605.07807}}.

\bibitem{r34} Zhang H., Liu K., Chen M. et~al. (2026). BenchCAD: A comprehensive, industry-standard benchmark for programmatic CAD. Preprint at arXiv. DOI: \href{https://doi.org/10.48550/arXiv.2605.10865}{\nolinkurl{10.48550/arXiv.2605.10865}}.

\bibitem{r35} Doris A.C., Sony J.T., Nehme G. et~al. (2026). CADBench: A multimodal benchmark for AI-assisted CAD program generation. Preprint at arXiv. DOI: \href{https://doi.org/10.48550/arXiv.2605.10873}{\nolinkurl{10.48550/arXiv.2605.10873}}.

\bibitem{r36} Wang L., Meng H., Xiang Z. et~al. (2026). Text2CAD-Bench: A benchmark for LLM-based text-to-parametric CAD generation. Preprint at arXiv. DOI: \href{https://doi.org/10.48550/arXiv.2605.18430}{\nolinkurl{10.48550/arXiv.2605.18430}}.

\bibitem{r37} Dong X., Zeng C., Li Z. et~al. (2026). MUSE: Benchmarking assembly structure and interface geometry in multi-component text-to-CAD generation. Preprint at arXiv. DOI: \href{https://doi.org/10.48550/arXiv.2605.28579}{\nolinkurl{10.48550/arXiv.2605.28579}}.

\bibitem{r38} Zhou Z., Han J., Du L. et~al. (2026). CAD-Judge: Toward efficient morphological grading and verification for text-to-CAD generation. In Proceedings of the IEEE International Conference on Acoustics, Speech and Signal Processing (ICASSP). pp. 1021--1025. DOI: \href{https://doi.org/10.1109/ICASSP55912.2026.11461978}{\nolinkurl{10.1109/ICASSP55912.2026.11461978}}.

\bibitem{r39} Bendsøe M.P. and Kikuchi N. (1988). Generating optimal topologies in structural design using a homogenization method. \textit{Comput. Methods Appl. Mech. Eng.} \textbf{71}:197--224. DOI: \href{https://doi.org/10.1016/0045-7825(88)90086-2}{\nolinkurl{10.1016/0045-7825(88)90086-2}}.

\bibitem{r40} Bendsøe M.P. and Sigmund O. (2004). \textit{Topology Optimization: Theory, Methods, and Applications}, 2nd ed. Springer. \url{https://doi.org/10.1007/978-3-662-05086-6}

\bibitem{r41} Sigmund O. and Maute K. (2013). Topology optimization approaches: A comparative review. \textit{Struct. Multidiscip. Optim.} \textbf{48}:1031--1055. DOI: \href{https://doi.org/10.1007/s00158-013-0978-6}{\nolinkurl{10.1007/s00158-013-0978-6}}.

\bibitem{r42} Deaton J.D. and Grandhi R.V. (2014). A survey of structural and multidisciplinary continuum topology optimization: Post 2000. \textit{Struct. Multidiscip. Optim.} \textbf{49}:1--38. DOI: \href{https://doi.org/10.1007/s00158-013-0956-z}{\nolinkurl{10.1007/s00158-013-0956-z}}.

\bibitem{r43} Allaire G., Dapogny C. and Frey P. (2014). Shape optimization with a level set based mesh evolution method. \textit{Comput. Methods Appl. Mech. Eng.} \textbf{282}:22--53. DOI: \href{https://doi.org/10.1016/j.cma.2014.08.028}{\nolinkurl{10.1016/j.cma.2014.08.028}}.

\bibitem{r44} Li R., Zheng C., Rupprecht C. et~al. (2025). DSO: Aligning 3D generators with simulation feedback for physical soundness. In Proceedings of the IEEE/CVF International Conference on Computer Vision (ICCV). pp. 6772--6783. DOI: \href{https://doi.org/10.1109/ICCV51701.2025.00637}{\nolinkurl{10.1109/ICCV51701.2025.00637}}.

\bibitem{r45} Guo M., Wang B., Ma P. et~al. (2024). Physically compatible 3D object modeling from a single image. In Advances in Neural Information Processing Systems 37. pp. 119260--119282. DOI: \href{https://doi.org/10.52202/079017-3789}{\nolinkurl{10.52202/079017-3789}}.

\bibitem{r46} Chen Y., Xie T., Zong Z. et~al. (2024). Atlas3D: Physically constrained self-supporting text-to-3D for simulation and fabrication. In Advances in Neural Information Processing Systems 37. pp. 102501--102530. DOI: \href{https://doi.org/10.52202/079017-3255}{\nolinkurl{10.52202/079017-3255}}.

\bibitem{r47} Christiano P.F., Leike J., Brown T.B. et~al. (2017). Deep reinforcement learning from human preferences. In Advances in Neural Information Processing Systems 30. pp. 4299--4307. DOI: \href{https://doi.org/10.48550/arXiv.1706.03741}{\nolinkurl{10.48550/arXiv.1706.03741}}.

\bibitem{r48} Ouyang L., Wu J., Jiang X. et~al. (2022). Training language models to follow instructions with human feedback. In Advances in Neural Information Processing Systems 35. pp. 27730--27744. DOI: \href{https://doi.org/10.52202/068431-2011}{\nolinkurl{10.52202/068431-2011}}.

\bibitem{r49} Rafailov R., Sharma A., Mitchell E. et~al. (2023). Direct preference optimization: Your language model is secretly a reward model. In Advances in Neural Information Processing Systems 36. pp. 53728--53741. DOI: \href{https://doi.org/10.52202/075280-2338}{\nolinkurl{10.52202/075280-2338}}.

\bibitem{r50} CadQuery contributors (2026). CadQuery (v2.7.0). Zenodo. \url{https://doi.org/10.5281/zenodo.18633916}

\bibitem{r51} Geuzaine C. and Remacle J.F. (2009). Gmsh: A 3-D finite element mesh generator with built-in pre- and post-processing facilities. \textit{Int. J. Numer. Methods Eng.} \textbf{79}:1309--1331. DOI: \href{https://doi.org/10.1002/nme.2579}{\nolinkurl{10.1002/nme.2579}}.

\bibitem{r52} Dhondt G. (2004). The Finite Element Method for Three-Dimensional Thermomechanical Applications. Wiley. DOI: \href{https://doi.org/10.1002/0470021217}{\nolinkurl{10.1002/0470021217}}.

\bibitem{r53} Hu E.J., Shen Y., Wallis P. et~al. (2022). LoRA: Low-rank adaptation of large language models. In International Conference on Learning Representations (ICLR). DOI: \href{https://doi.org/10.48550/arXiv.2106.09685}{\nolinkurl{10.48550/arXiv.2106.09685}}.

\bibitem{r54} Wilson E.B. (1927). Probable inference, the law of succession, and statistical inference. \textit{J. Am. Stat. Assoc.} \textbf{22}:209--212. DOI: \href{https://doi.org/10.1080/01621459.1927.10502953}{\nolinkurl{10.1080/01621459.1927.10502953}}.

\bibitem{r55} Fagerland M.W., Lydersen S. and Laake P. (2013). The McNemar test for binary matched-pairs data: mid-p and asymptotic are better than exact conditional. \textit{BMC Med. Res. Methodol.} \textbf{13}:91. DOI: \href{https://doi.org/10.1186/1471-2288-13-91}{\nolinkurl{10.1186/1471-2288-13-91}}.
\end{thebibliography}
\end{document}